\documentclass[11pt]{article}
\usepackage[preprint]{acl}
\usepackage{times}
\usepackage{latexsym}
\usepackage[T1]{fontenc}
\usepackage[utf8]{inputenc}
\usepackage{microtype}
\usepackage{inconsolata}
\usepackage{graphicx}
\usepackage{amsmath,amssymb}
\usepackage{booktabs,multirow}
\usepackage{algorithm,algorithmic}

\title{DepMem: Reusable Dependency Memory for Syntax-Conditioned Lexical Reconstruction}
\author{Ping Chen, Chengtao Lin, Wei Ding\\University of Massachusetts Boston\\ping.chen@umb.edu}
\begin{document}
\maketitle
\begin{abstract}
Explicit graph memory turns recurring dependency relationships into a reusable resource for lexical prediction. We introduce DepMem, a persistent directed graph over training-corpus lemma--part-of-speech types, and DepMem-MLM, which couples graph-neighborhood candidate intersections with direction-aware occurrence-level convolution. We evaluate reconstruction conditioned on complete-sentence parses obtained before masking. On Penn Treebank and WikiText-2, 9.76M- and 15.24M-parameter models attain full-vocabulary reconstruction pseudo-perplexities of 8.00 and 8.50 on graph-covered sampled targets. With coverage of 73.1\% and 65.5\%, candidate-restricted top-1 accuracy reaches 46.6\% and 41.8\%, and top-5 accuracy reaches 61.5\% and 55.6\%, despite median candidate sets exceeding 150 types. A matched topology control favors dependency edges in every seed, while degree-preserving rewiring reduces candidate coverage from 72.1\% to 40.3\% in a separate PTB control. These findings demonstrate a compact reconstruction component that pairs occurrence-specific contextual prediction with inspectable corpus support, motivating syntax-conditioned lexical assistance on bounded document collections.
\end{abstract}

\section{Introduction}

Recurring lexical relationships are a reusable resource for language modeling. Masked language models such as BERT and RoBERTa learn contextual representations from sequence input \citep{devlin2019bert,liu2019roberta}, and structural probes recover dependency information from these representations \citep{hewitt-manning-2019-structural}. Explicit syntactic memory offers a complementary design: retain corpus-attested lexical relationships in an inspectable index and use a compact contextual encoder to select among compatible words. We study \emph{lexical prediction given syntax}, a factorization that makes both corpus support and contextual reconstruction measurable.

We introduce \emph{DepMem}, a persistent directed dependency graph that serves as reusable lexical memory. A parser maps training sentences to dependency arcs; occurrences with the same lemma and part-of-speech (POS) tag share a corpus-level node. Merging their arcs yields a graph whose neighborhoods retain recurring lexical relationships. DepMem-MLM uses direction-aware convolution on each sentence's dependency graph and queries DepMem to retrieve candidates supported by a masked position's visible neighbors. The corpus graph supplies lexical support, and the sentence encoder computes occurrence-specific predictions.

DepMem introduces a graph-memory design with a compositional lexical-retrieval operation. The corpus graph pools adjacency across lexical types; sentence graphs retain distinct occurrences for contextual computation. A position's head and dependents query the memory through intersections of directional neighborhoods. Supporting arcs can come from different training sentences, so their complete configuration need not have appeared jointly. The resulting architecture makes corpus connectivity operational in lexical prediction: graph queries constrain candidate ranks, while the occurrence encoder learns full-vocabulary scores independently of that restriction. This combination makes syntactic memory reusable, query-specific, and directly testable through support and reconstruction measurements.

The motivating setting is a \emph{bounded text collection with recurring vocabulary and constructions}, such as technical manuals or internal company documentation. Domain-adaptation research establishes the relevance of domain-specific text \citep{gururangan-etal-2020-dont}, and limited-data research highlights the importance of studying compact models \citep{warstadt-etal-2023-findings}. Our approach uses pretrained linguistic resources to study corpus-specific reconstruction on PTB and WikiText-2. Complete sentences supply the parsed scaffold before masking (\S\ref{sec:input}). This input boundary matches a prospective lexical-editing workflow: select a word in an existing document, score replacements, and expose the corpus relationships supporting each suggestion.

We contribute:
\begin{itemize}\setlength\itemsep{0pt}
\item \textbf{DepMem: a persistent dependency graph memory.} Shared lexical nodes consolidate corpus arcs; directional neighborhood queries compose lexical support in an index occupying 6.2\,MB on PTB and 14.5\,MB on WT2 (\S\ref{sec:depmem}).
\item \textbf{DepMem-MLM: a two-level graph architecture.} Occurrence-level convolution scores lexical types, while corpus-graph intersections constrain their ranks; training and likelihood scoring retain full-vocabulary normalization (\S\ref{sec:model}).
\item \textbf{Reconstruction under substantial lexical ambiguity.} Top-1 accuracy reaches 46.6\% and 41.8\% on covered targets, with median candidate sets exceeding 150 types and coverage of 73.1\% and 65.5\% (\S\ref{sec:exp}).
\end{itemize}
Matched topology and rewiring controls connect reconstruction performance to sentence dependency paths and candidate coverage to the identities of stored lexical relationships.

\section{Related Work}
\label{sec:related}

\paragraph{Dependency representations and lexical memory.}
Dependency embeddings and SynGCN learn lexical representations from syntactic contexts; SemGCN incorporates lexical semantic relations \citep{levy2014dependency,vashishth2019incorporating}. Tree-LSTMs and dependency GCNs encode sentence structure \citep{tai2015treelstm,marcheggiani2017encoding}. Selectional-preference models estimate predicate--argument plausibility from observed fillers and distributional similarity \citep{erk-etal-2010-flexible}. Distributional Memory formalizes weighted corpus triples as a third-order tensor for semantic vector-space modeling, leaving direct graph algorithms to future work \citep{baroni-lenci-2010-distributional}. DepMem introduces a persistent directed graph as prediction-time lexical memory: directional neighborhood intersections retrieve supported candidates, coupled to occurrence-level neural reconstruction. Its contribution is this executable graph-memory architecture, with corpus support and predictive performance measured separately.

\paragraph{Recent structural inductive biases.}
Syntactic Smoothing distributes training signal across syntactically similar tokens through a modified likelihood objective \citep{diehl-martinez-etal-2024-mitigating}. Intermediate pretraining on syntactic transformations strengthens structural generalization \citep{lindemann-etal-2024-strengthening}, while pre-pretraining on hierarchical formal languages improves subsequent natural-language loss and linguistic generalization \citep{hu-etal-2025-circuits}. These approaches introduce structural biases through objectives or curricula. DepMem couples persistent dependency adjacency at prediction time with sentence edges for contextual computation, explicitly measuring lexical support and selection.

\paragraph{External lexical memory.}
Non-parametric memory can complement parametric language representations. $k$NN language models retrieve previously observed contexts \citep{khandelwal2019generalization}; RETRO conditions autoregressive prediction on retrieved document chunks \citep{borgeaud-etal-2022-improving}. More closely related, Nonparametric Masked Language Modeling predicts masked tokens or phrases through dense retrieval from a reference corpus \citep{min-etal-2023-nonparametric}. Domain-adapted $k$NN models combine neural adaptation with an additional datastore and learned neighbor rescoring \citep{bhardwaj-etal-2023-adaptation}. The recent Engram preprint studies deterministic $N$-gram lookup as a memory primitive complementary to neural computation \citep{cheng-etal-2026-conditional}. DepMem contributes a different retrieval key and output object: dependency-neighbor constraints return compatible lemma--POS types through set intersection. The memory consolidates lexical adjacency across occurrences, and the query exposes the pairwise relationships that license each candidate.

\paragraph{Language modeling with finite data.}
The BabyLM challenges establish data-constrained modeling as an active setting for architectural and objective innovation \citep{warstadt-etal-2023-findings,charpentier-etal-2025-findings}. Our finite-corpus study characterizes lexical support, ambiguity, and reconstruction for a compact predictor paired with a corpus index and pretrained linguistic resources.

\paragraph{Conditional reconstruction and scoring.}
We adopt established graph message passing \citep{kipf2017semi,gilmer2017neural}, contrastive learning \citep{oord2018representation}, and adaptive softmax \citep{DBLP:journals/corr/GraveJCGJ16}. Following masked-encoder pseudo-likelihood scoring \citep{salazar-etal-2020-masked}, we define a sampled lemma--POS reconstruction protocol (\S\ref{sec:protocol}). Full-vocabulary likelihood, candidate-restricted accuracy, and coverage measure complementary aspects of the component.

\section{DepMem: Lexical Dependency Memory}
\label{sec:depmem}

\subsection{Definition and construction}

Let $\mathcal D_{\mathrm{train}}$ be the training sentences and $\mathrm{Tree}(s)$ a parser-produced dependency tree. Each token occurrence $w$ maps to $\nu(w)=(\mathrm{lemma}(w),\mathrm{POS}(w))$. Let $\mathcal W_{\mathrm{train}}$ contain their non-punctuation token occurrences. The type-level DepMem graph $\mathcal G=(V,E)$ is
\begin{align}
V &= \{\nu(w):w\in\mathcal W_{\mathrm{train}}\},\\
E &= \{(\nu(h),\nu(d),r):h\xrightarrow r d\in\mathrm{Tree}(s),\nonumber\\
&\qquad s\in\mathcal D_{\mathrm{train}},\ \nu(h),\nu(d)\in V\}.
\end{align}
Repeated labeled arcs are merged, with $r$ denoting the parser-provided dependency label. Punctuation nodes and incident arcs are omitted. The index is constructed from training text only.

Two direction-specific adjacency tables are derived from $E$:
\begin{align}
\Delta(u)&=\{v:\exists r\ (u,v,r)\in E\},\\
\Pi(v)&=\{u:\exists r\ (u,v,r)\in E\}.
\end{align}
The stored labels make the graph inspectable; the current candidate lookup and encoder distinguish direction rather than relation type.

\begin{algorithm}[t]
\caption{DepMem construction}
\label{alg:depmem}
\begin{algorithmic}[1]
\REQUIRE parsed training sentences $\mathcal D_{\mathrm{train}}$
\STATE $V\leftarrow\emptyset$; $E\leftarrow\emptyset$
\FOR{each sentence $s\in\mathcal D_{\mathrm{train}}$}
\STATE add non-punctuation types $\nu(w)$ to $V$
\FOR{each arc $h\xrightarrow r d\in\mathrm{Tree}(s)$}
\IF{both endpoints are non-punctuation}
\STATE $E\leftarrow E\cup\{(\nu(h),\nu(d),r)\}$
\ENDIF
\ENDFOR
\ENDFOR
\STATE derive $\Delta,\Pi$ from $E$
\RETURN $V,E,\Delta,\Pi$
\end{algorithmic}
\end{algorithm}

Lemmatization shares adjacency evidence across inflectional variants such as \emph{eat}, \emph{ate}, and \emph{eating}. POS separates syntactically distinct uses such as $\mathit{bank}_{\textsc{noun}}$ and $\mathit{bank}_{\textsc{verb}}$, while lexical senses within a lemma--POS type remain merged. The resulting index organizes observed lexical relationships by syntactic adjacency.

\subsection{Construction cost and graph growth}
\label{sec:cost}

\begin{table}[t]
\centering
\footnotesize
\setlength{\tabcolsep}{3pt}
\begin{tabular}{lrrrrr}
\toprule
\textbf{Corpus} & \textbf{Sent.} & \textbf{Words} & \textbf{Nodes} & \textbf{Arcs} & \textbf{Size} \\
\midrule
PTB & 44,134 & 1.17M & 12,389 & 1.11M & 6.2\,MB \\
WT2 & 93,529 & 2.61M & 35,137 & 2.22M & 14.5\,MB \\
\bottomrule
\end{tabular}
\caption{Reported training-split preprocessing totals and stored index sizes. Arc totals are construction summaries, not identified with $|E|$ (Appendix~\ref{app:reporting}). Single-machine parsing time with \texttt{en\_core\_web\_sm} / \texttt{en\_core\_web\_trf}: 0:58 / 1:20 (PTB), 1:39 / 2:13 (WT2).}
\label{tab:depmemstats}
\end{table}

The stored PTB and WT2 graphs occupy 6.2\,MB and 14.5\,MB, respectively, with a one-time parsing step (Table~\ref{tab:depmemstats}). The reported CNN parser is approximately $1.3$--$1.4\times$ faster than the transformer pipeline on these corpora.

\begin{figure*}[t]
\centering
\includegraphics[width=0.95\textwidth]{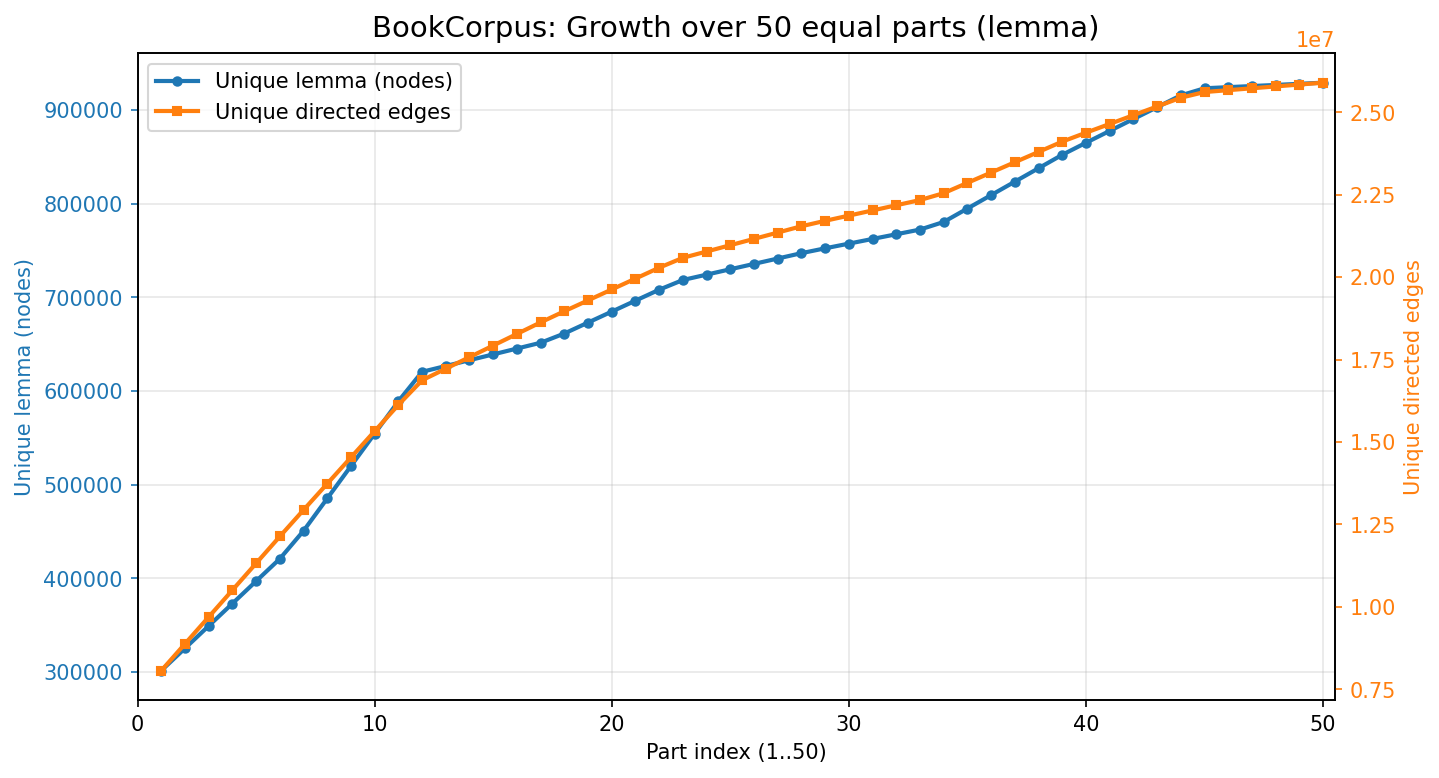}
\caption{BookCorpus index construction: cumulative lemma nodes and unique directed edges over 50 parts ingested in file order.}
\label{fig:growth}
\end{figure*}

Figure~\ref{fig:growth} records graph growth on BookCorpus \citep{7410368}, reported as 11,038 books and approximately 985M words (about 1.3B tokens, 5\,GB of text). The final counts are approximately 0.93M nodes and 26M edges. This construction study shows how repeated lexical relationships are consolidated into a persistent type-level index. The empirical growth curve reflects file order and corpus composition, including BookCorpus's documented duplication \citep{bandy-vincent-2021-documentation}. BookCorpus is used here to examine index construction; the neural experiments use PTB and WikiText-2.

\section{Syntax-Conditioned Reconstruction}
\label{sec:model}

\subsection{Sentence input and masking}
\label{sec:input}

For sentence $s$, let $\mathcal G_s=(V_s,E_s)$ contain non-punctuation token \emph{occurrences} and parsed arcs whose endpoints survive that omission, with type map $\nu(w)=(\mathrm{lemma}(w),\mathrm{POS}(w))$. We sample masked positions $\mathcal M\subseteq V_s$ whose target types lie in $V$, set their lexical features to zero, and retain these edges. Unmasked represented types use learned embeddings; unmapped types have zero lexical features. The predictor estimates
\begin{equation}
p_\theta(y_m\mid\mathbf X_{\setminus\mathcal M},\mathrm{Tree}(s)),
\label{eq:conditional}
\end{equation}
where $y_m=\nu(m)$ is a lemma--POS type. Up to $\min(|V_s|,1000)$ distinct single- or multi-position masks per sentence per epoch provide repeated reconstruction supervision, termed stochastic multi-mask supervision (SMMS).

The parser processes the complete sentence before masking, so retained attachments can depend on the original target even though its lexical embedding is hidden. Equation~\eqref{eq:conditional} therefore defines \emph{structure-conditioned reconstruction} with target-informed structural side information. This factorization holds the syntactic scaffold fixed while learning lexical content.

\subsection{Direction-aware message passing}

Let $E_s^\to$ contain head-to-dependent edges and $E_s^\leftarrow$ their reversals. Layer $k$ sums separately parameterized graph convolutions:
\begin{align}
\mathbf A^{(k)} &= \mathrm{GCN}_{\to}(\mathbf H^{(k-1)},E_s^\to)\nonumber\\
&\quad+\mathrm{GCN}_{\leftarrow}(\mathbf H^{(k-1)},E_s^\leftarrow),\\
\mathbf H^{(k)} &= \mathbf H^{(k-1)}\nonumber\\
&\quad+\mathrm{Drop}(\mathrm{ReLU}(\mathrm{LN}(\mathbf A^{(k)}))).
\end{align}
Each GCN uses degree-normalized propagation \citep{kipf2017semi}, with normalization within its directional edge set. $\mathbf H^{(0)}$ denotes hidden-width input representations; the residual assumes matching widths. Four layers use $d_h=512$, layer normalization, and dropout. Relation labels are stored in the corpus graph but are not separate message-passing parameters.

The target state is fused with a sentence summary $\bar{\mathbf h}=|V_s|^{-1}\sum_{v\in V_s}\mathbf h_v^{(K)}$:
\begin{align}
\mathbf q_m&=[\mathbf h_m^{(K)}\|\bar{\mathbf h}],\\
\mathbf h_m^{\mathrm{fus}}&=\mathrm{Drop}(\mathbf W_{\mathrm{fus}}\mathbf q_m+\mathbf b_{\mathrm{fus}}).
\end{align}

\subsection{Output and training objectives}

The output head defines a normalized distribution over the full type vocabulary $V$. PTB uses no adaptive cutoffs; WT2 uses adaptive softmax with cutoffs at 15k and 25k \citep{DBLP:journals/corr/GraveJCGJ16}. The primary objective is full-vocabulary cross-entropy:
\begin{equation}
\mathcal L_{\mathrm{CE}}=\mathbb E_{\mathcal M}\left[\sum_{m\in\mathcal M}-\log p_\theta(y_m\mid\cdot)\right].
\end{equation}
Candidate restrictions apply to ranking and decoding; training uses the full-vocabulary likelihood.

A contrastive objective \citep{oord2018representation} aligns the fused state with a pretrained lexical space $\mathbf Z$. Let $\mathbf p_m=\mathbf W_{\mathrm{sem}}\mathbf h_m^{\mathrm{fus}}$ project into that space, $\mathbf z^+=\mathbf Z[y_m]$, and $\mathbf z_j^-$ be 256 uniformly sampled negatives. Write $s_m^+=\mathbf p_m^\top\mathbf z^+/\tau$ and $s_{mj}^-=\mathbf p_m^\top\mathbf z_j^-/\tau$, with temperature $\tau=0.1$. Then
\begin{equation}
\mathcal L_{\mathrm{SEM},m}=-\log\frac{e^{s_m^+}}{e^{s_m^+}+\sum_j e^{s_{mj}^-}}.
\end{equation}
With $\mathcal L_{\mathrm{SEM}}=\mathbb E_{\mathcal M}[\sum_{m\in\mathcal M}\mathcal L_{\mathrm{SEM},m}]$, the combined objective is $\mathcal L=\mathcal L_{\mathrm{CE}}+\alpha\mathcal L_{\mathrm{SEM}}$, with $\alpha=1.2$. The model draws on the pretrained parser and lexical space alongside its trainable parameters and corpus index; Appendix~\ref{app:reporting} summarizes resource accounting.

\subsection{Candidate sets and full-vocabulary scores}
\label{sec:candidates}

For single-target evaluation, candidates satisfy the visible head/dependent adjacencies. For a non-root position $m$ with head $p$ and dependents $\mathrm{Ch}(m)$,
\begin{equation}
\mathcal C_m=\Delta(\nu(p))\cap\bigcap_{c\in\mathrm{Ch}(m)}\Pi(\nu(c)).
\label{eq:cand}
\end{equation}
The child intersection is unrestricted when there are no children. At a root, the absent head constraint is omitted. Unknown neighbor types have empty adjacency lookups. A position with no observable neighbor constraints has no graph-licensed candidates. Empty raw sets use unrestricted-vocabulary decoding; this fallback does not make the position graph-covered. Candidate lookup is defined for single-target evaluation, where neighboring lexical features are visible; it is not part of multi-mask training loss.

This rule does not directly read the target lemma or POS, and it does not use relation labels. It checks pairwise attestation, not whether the full neighborhood appeared as a unit. More child constraints can only reduce the raw intersection. A legitimate novel adjacency can exclude the target even when every lexical type is familiar.

For illustration, suppose the training corpus contains $\mathit{buy}_{\textsc{verb}}\to\mathit{car}_{\textsc{noun}}$ and $\mathit{car}_{\textsc{noun}}\to\mathit{electric}_{\textsc{adj}}$ in separate sentences. Reconstructing a noun under \emph{buy} with dependent \emph{electric} admits \emph{car} through $\Delta(\mathit{buy}_{\textsc{verb}})\cap\Pi(\mathit{electric}_{\textsc{adj}})$. This illustrative query composes existing arcs without requiring an observed joint neighborhood. The index supplies a discrete attestation test; the encoder scores candidates using the current sentence. Inspecting the supporting arcs explains index membership rather than the neural score or semantic appropriateness of a replacement.

For graph-restricted ranking, scores outside $\mathcal C_m$ are masked. The decoding design also allows a semantic filter that removes candidates with cosine similarity below $\gamma=0.4$ in $\mathbf Z$ before selection or sampling. This filtering is a decoding option; the likelihood is evaluated over the full vocabulary.

For likelihood, the gold type's log-probability is gathered \emph{before} candidate masking, without renormalization over $\mathcal C_m$. Full-vocabulary scoring keeps the probability denominator independent of candidate-set size, while candidate restriction evaluates selection among graph-compatible alternatives.

\begin{algorithm}[t]
\caption{Reconstruction and candidate ranking}
\label{alg:depmemmlm}
\begin{algorithmic}[1]
\REQUIRE sentence graphs; corpus tables $\Delta,\Pi$; lexical space $\mathbf Z$
\FOR{each training batch}
\STATE sample $\mathcal M$ and zero its lexical features
\STATE encode $E_s$ with direction-aware layers
\STATE fuse target states and sentence summary
\STATE compute full-vocabulary $\mathcal L_{\mathrm{CE}}$ and $\mathcal L_{\mathrm{SEM}}$
\STATE update parameters on the combined objective
\ENDFOR
\STATE \textbf{Evaluation:} mask one eligible target per sentence
\STATE gather its full-vocabulary log-probability
\STATE construct raw $\mathcal C_m$; record coverage and size
\STATE mask candidate scores for top-$k$ ranking
\end{algorithmic}
\end{algorithm}

\subsection{Evaluation protocol}
\label{sec:protocol}

The main evaluation samples one eligible non-punctuation target per held-out sentence, producing a set $\mathcal Q$ of sentence-position pairs $(s,m)$ with targets in the lemma--POS output vocabulary. A query is covered if $y_m\in\mathcal C_m$, giving $\mathcal Q_{\mathrm{cov}}$. Let $\ell_{s,m}=-\log p_\theta(y_m\mid\cdot)$ be its full-vocabulary reconstruction loss. For subset $A\subseteq\mathcal Q$,
\begin{equation}
\mathrm{PPPL}(A)=\exp\left(\frac{1}{|A|}\sum_{(s,m)\in A}\ell_{s,m}\right).
\end{equation}
We call this sampled reconstruction pseudo-perplexity (PPPL), following the pseudo-likelihood scoring principle \citep{salazar-etal-2020-masked}. Sampling one position per sentence gives a different weighting from an exhaustive token-level pass. ``All positions'' denotes all evaluated eligible queries with unrestricted output; it does not imply exhaustive scoring of every raw token.

Covered PPPL uses full-vocabulary probabilities on $\mathcal Q_{\mathrm{cov}}$ and is the model-selection criterion. Top-1/top-5 accuracy measures candidate-restricted rank on that subset. Coverage is $|\mathcal Q_{\mathrm{cov}}|/|\mathcal Q|$. Empty raw sets are uncovered and therefore excluded from covered accuracy, irrespective of a decoding fallback. Because coverage depends on the known correct label, it is an evaluation diagnostic, not an inference-time rule for recognizing when an unknown target will be recoverable. An exhaustive candidate-size pass is reported separately.

\section{Experiments}
\label{sec:exp}

\paragraph{Benchmarks and training.}
PTB \citep{ptb1993} and WikiText-2 \citep{wikitext2016} are the neural-model evaluation corpora. Their conventional sequence benchmarks have 929k/73k/82k and 2.1M/217k/245k train/validation/test tokens, with approximately 10k and 33k word vocabularies \citep{wikitext2016}. Graph construction uses training text only. The reported parsers are spaCy 3.8 \texttt{en\_core\_web\_sm} (PTB) and \texttt{en\_core\_web\_trf} (WT2).

The model uses four Bi-GCN layers, hidden width 512, dropout 0.1, Adam at $10^{-3}$, weight decay $8\times10^{-5}$, ReduceLROnPlateau, and 100 epochs. Appendix~\ref{app:hyper} lists the settings. Primary results use seeds 42--44; other configurations and single-seed results are identified separately.

\subsection{Coverage and candidate ambiguity}
\label{sec:coverage}

\begin{table}[t]
\centering
\footnotesize
\setlength{\tabcolsep}{1.8pt}
\begin{tabular}{lcc}
\toprule
 & \textbf{PTB} & \textbf{WT2} \\
\midrule
Coverage, $y_m\in\mathcal{C}_m$ (\%) & 73.1$\pm$0.6 & 65.5$\pm$0.3 \\
Empty-set rate (\%) & 2.20$\pm$0.10 & 3.57$\pm$0.09 \\
Mean $|\mathcal{C}_m|$, all positions & 450.9 & 879.0 \\
Mean $|\mathcal{C}_m|$, covered & 594.8$\pm$5.6 & 1199.1$\pm$9.3 \\
Median $|\mathcal{C}_m|$, covered (seed range) & 151--154 & 194--205 \\
Covered with $|\mathcal{C}_m|=1$ (\%) & 1.25 & 1.06 \\
Covered with $|\mathcal{C}_m|\ge10$ (\%) & 89.9 & 90.5 \\
\bottomrule
\end{tabular}
\caption{Coverage and candidate-set statistics on the test split (one masked occurrence per eligible sentence, seeds 42--44). ``All positions'' in the size row is a separate exhaustive candidate pass with empty sets counted as zero; the sampled means are $461.7\pm6.5$ and $859.7\pm3.2$.}
\label{tab:cand}
\end{table}

The training-derived index supports the correct type for 73.1\% of sampled PTB targets and 65.5\% of sampled WT2 targets (Table~\ref{tab:cand}). Candidate intersections preserve substantial lexical ambiguity: median covered sets contain 151--154 and 194--205 types across seeds, about 90\% contain at least ten candidates, and only approximately 1\% are singletons. These statistics leave a substantial ranking problem after lookup. Raw candidate sets are empty in only 2--4\% of sampled cases; coverage separately records whether a nonempty set contains the correct target.

\subsection{Reconstruction results and reference models}

\begin{table*}[t]
\centering
\small
\begin{tabular}{llrrrrcc}
\toprule
& \textbf{Model} & \textbf{Total} & \textbf{Other} & \textbf{Emb.} & \textbf{PPPL} & \textbf{Top-1} & \textbf{Top-5} \\
\midrule
\multirow{6}{*}{PTB}
 & \textbf{DepMem-MLM, covered} & 9.76M & 8.52M & 1.24M & 8.00$\pm$0.34 & 46.6$\pm$0.9 & 61.5$\pm$0.7 \\
 & DepMem-MLM, all positions$^\dagger$ & 10.13M & 7.04M & 3.09M & 20.30 & -- & -- \\
 & BERT       & 9.54M & 3.63M & 5.91M & 17.37 & -- & -- \\
 & RoBERTa    & 10.00M & 3.11M & 6.89M & 15.62 & -- & -- \\
 & DeBERTa-V3 & 10.00M & 4.12M & 5.88M & 10.04 & -- & -- \\
 & ModernBERT & 9.66M & 3.21M & 6.45M & 16.82 & -- & -- \\
\midrule
\multirow{6}{*}{WT2}
 & \textbf{DepMem-MLM, covered} & 15.24M & 11.68M & 3.56M & 8.50$\pm$0.18 & 41.8$\pm$0.3 & 55.6$\pm$0.3 \\
 & DepMem-MLM, all positions$^\dagger$ & 20.23M & 11.92M & 8.31M & 28.66 & -- & -- \\
 & BERT       & 20.97M & 12.11M & 8.86M & 47.90 & -- & -- \\
 & RoBERTa    & 20.16M & 7.22M & 12.93M & 45.23 & -- & -- \\
 & DeBERTa-V3 & 19.97M & 11.29M & 8.68M & 36.13 & -- & -- \\
 & ModernBERT & 19.94M & 9.06M & 10.88M & 32.87 & -- & -- \\
\bottomrule
\end{tabular}
\caption{Test reconstruction results and parameter budgets. DepMem rows use full-vocabulary lemma--POS PPPL; covered rows use graph-covered targets and candidate-restricted accuracy (\%). Reference encoders use subword PPPL without supplied parses. These settings have different prediction units and conditioning. Emb. and Other denote the reported embedding and remaining parameter partitions. $^\dagger$Earlier single-seed configurations without adaptive softmax, distinct from the primary covered models.}
\label{tab:context}
\end{table*}

The primary models recover the correct lemma--POS type with top-1 accuracy of $46.6\pm0.9$\% on PTB and $41.8\pm0.3$\% on WT2; top-5 accuracy reaches $61.5\pm0.7$\% and $55.6\pm0.3$\% (Table~\ref{tab:context}). These covered-target results accompany full-vocabulary PPPL of $8.00\pm0.34$ and $8.50\pm0.18$. Read together with Table~\ref{tab:cand}, they demonstrate substantial lexical selection with median candidate sets above 150 types and coverage of roughly two-thirds to three-quarters of sampled targets.

A five-item shortlist recovers an additional 14.9 percentage points of covered PTB targets and 13.8 points on WT2 relative to the first-ranked prediction. Under the evaluated structural conditioning, a compact predictor concentrates the observed answer into a small set of choices even when the graph admits hundreds of alternatives. This motivates replacement assistance with a shortlist. Full-vocabulary likelihood complements these rank measurements: its denominator is unchanged by candidate restriction, so shrinking the shortlist does not mechanically improve the likelihood score.

The primary trainable models use 9.76M and 15.24M parameters, with an additional 14.5\,MB index on WT2. Model size, index size, coverage, and reconstruction together describe this compact predictor's operating profile. As architectural context, the WT2 model has 23.6--27.3\% fewer trainable parameters than the four reported sequence references, whose totals range from 19.94M to 20.97M; these are descriptive budgets across their respective prediction settings.

Table~\ref{tab:context} also places the graph model alongside four compact masked sequence encoders: BERT, RoBERTa, DeBERTa-family, and ModernBERT \citep{devlin2019bert,liu2019roberta,He2021DeBERTaV3ID,warner-etal-2025-smarter}. Their width, intermediate size, and layer count were reduced to the reported parameter budgets. They were trained from scratch on the same reported split with 15\% masking; the DeBERTa-V3 architecture was adapted to this MLM objective. The table makes overall model size and its reported embedding/non-embedding partition visible.

The earlier DepMem configurations report all-position PPPL of 20.30 and 28.66, complementing the primary three-seed covered-target results. They are separate single-seed configurations with the parameter totals shown in the table. Sequence references predict subwords from sequence input; DepMem predicts lemma--POS types with supplied syntax. Thus, Table~\ref{tab:context} reports each architecture's results in its own prediction setting, alongside a transparent accounting of trainable model size.

\begin{figure*}[t]
\centering
\includegraphics[width=0.95\textwidth]{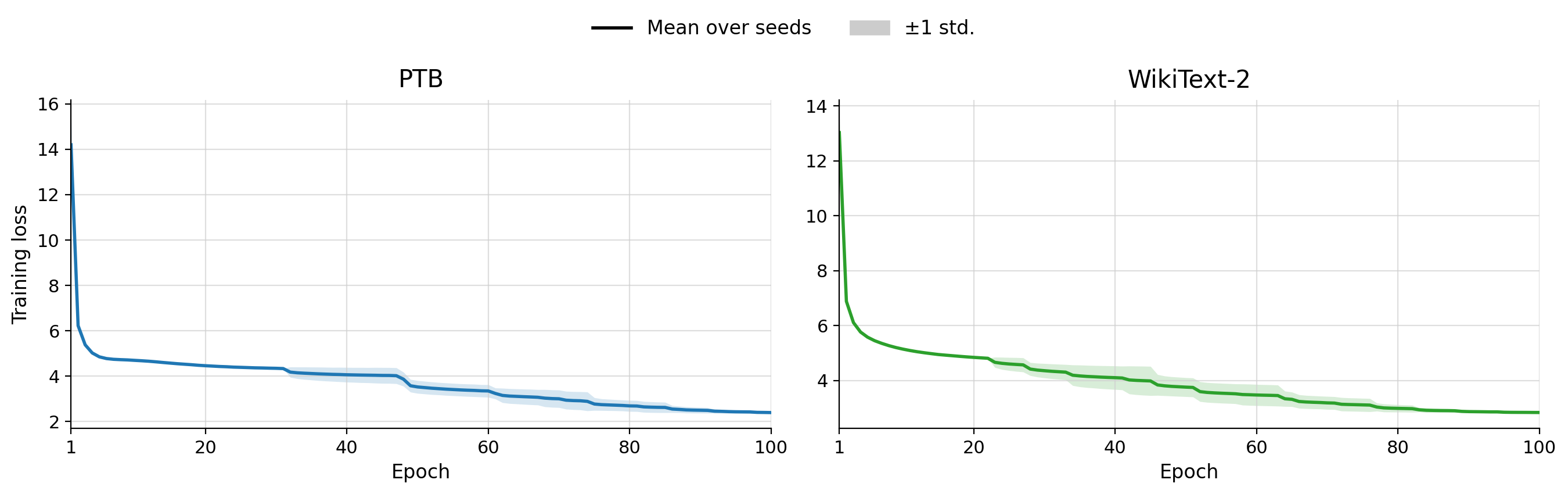}
\caption{Training loss over 100 epochs, with the mean and one standard deviation across seeds 42--44.}
\label{fig:stability}
\end{figure*}

\subsection{Dependency topology and lexical support}
\label{sec:chain}

Dependency edges improve reconstruction in every reported seed of the matched PTB topology control. With the same encoder architecture, parameter budget, training data, and dependency-neutral initialization, all-position PPPL improves from $20.23\pm0.03$ for a left-to-right chain to $19.94\pm0.12$ for parse edges (three seeds). This within-configuration result directly supports a benefit from dependency-organized sentence message passing.

The corpus index also retains useful lexical specificity. In a separate PTB candidate-index control, the DepMem index covers 72.1\% of held-out positions, compared with 40.3\% after degree-preserving random rewiring: a 31.8-percentage-point difference. Preserving the observed lexical adjacency therefore supplies substantially more held-out support than preserving the degree sequence alone. This tests the identities of stored lexical relationships, complementing the topology control's test of contextual message paths. The control also pairs each encoder with a directed co-occurrence index.

Candidate-conditioned control scores reverse order across encoders: parse encoder, co-occurrence $4.625\pm0.022$ versus DepMem $4.805\pm0.022$; chain encoder, DepMem $4.434\pm0.008$ versus co-occurrence $4.868\pm0.011$. Each candidate graph covers a different subset, with 56,182 test positions covered by both. These candidate-conditioned scores use graph-specific covered subsets and do not provide a common-population ranking of the indices. They are separate from the main full-vocabulary protocol. The topology and rewiring results address sentence message paths and lexical-support specificity, respectively.

\subsection{Parser sensitivity and optimization}
\label{sec:parser}

For the earlier WT2 all-position configuration, replacing the transformer parser with the CNN parser changes reported top-1/top-5 accuracy from $44.7/62.1$ to $44.7/61.8$ and PPPL from $28.7$ to $30.8$ (single seed). Both tested pretrained English pipelines support similar reconstruction accuracy, with lower PPPL for the transformer pipeline. This provides a practical parser choice for the reported setting.

Training losses decrease smoothly across seeds (Figure~\ref{fig:stability}). The primary three-seed score deviations are below 0.35 PPPL and one top-1 percentage point, indicating consistent reconstruction performance across the reported runs. Per-epoch times are 188\,s on PTB and 381\,s on WT2 on one GPU. Appendix~\ref{app:ablation} reports the contrastive-term and output-configuration comparisons.

\section{Discussion}
\label{sec:discussion}

\paragraph{Reusable support and contextual selection.}
DepMem makes graph memory an active part of lexical prediction. Its corpus graph defines support through reusable adjacency, and the occurrence encoder scores alternatives in context. The primary results demonstrate substantial reconstruction within large candidate sets. Removing the auxiliary contrastive term retains most of the reported PTB performance: PPPL 8.03, top-1 46.1\%, and top-5 60.9\% (seed 42; Appendix~\ref{app:ablation}). This comparison places the auxiliary objective in perspective alongside the proposed graph memory and reconstruction architecture.

\paragraph{Why intrinsic reconstruction matters.}
Reconstruction directly measures the component's intended function. Full-vocabulary PPPL measures the probability assigned to the observed type, candidate-restricted accuracy measures selection among compatible alternatives, and coverage quantifies the reach of corpus support. Together, they characterize the component before integration into a larger system. Pseudo-likelihood sentence scoring illustrates the broader relevance of conditional lexical scores \citep{salazar-etal-2020-masked}; our combined measurements extend this perspective to explicit lexical memory.

The evaluation separates questions that an aggregate application score would combine: whether corpus evidence supports a held-out type, how the combined predictor ranks it among supported alternatives, and whether sentence dependency paths improve reconstruction. The topology control supports an encoder-side prediction benefit; rewiring establishes the specificity of the index's held-out coverage. These complementary findings characterize different operations in the integrated system. Together, these measurements characterize the proposed graph-memory architecture: reusable lexical support, occurrence-level reconstruction, and the predictive value of sentence dependency paths.

\paragraph{Relevance to bounded document collections.}
PTB and WikiText-2 test the neural component in a finite-corpus setting where recurring lexical relationships can be stored explicitly. A prospective use is lexical editing of complete documents: a selected word supplies an existing parsed scaffold, the predictor scores alternatives for that position, and the index exposes which proposed head/dependent relationships have corpus support. This workflow matches the structural input used in our study and motivates replacement assistance within technical manuals or internal documentation. Corpus absence indicates unsupported usage rather than an invalid choice. The design provides a concrete path from intrinsic reconstruction to tools combining contextual scores with inspectable lexical evidence.

\section{Conclusion}

We introduce DepMem, a persistent dependency graph memory, and DepMem-MLM, which couples its compositional candidate queries to occurrence-level graph computation. On PTB and WikiText-2, compact models attain covered PPPL of 8.00 and 8.50 and top-1 accuracy of 46.6\% and 41.8\%, with substantial coverage and candidate ambiguity. Matched topology and rewiring controls support the value of sentence dependency paths and corpus-specific lexical adjacency. The study demonstrates how a small contextual predictor can be paired with inspectable syntactic memory, providing a concrete foundation for syntax-conditioned lexical assistance on bounded document collections.

\section*{Limitations}

Our evaluation studies syntax-conditioned lemma--POS reconstruction on two English benchmarks. Complete sentences are parsed before masking, so the results assume target-informed structural side information; prediction from genuinely incomplete text would require a separate structure estimator. Covered metrics describe a diagnostic subset selected using known targets, with coverage reported alongside accuracy and PPPL. Lemma-level prediction leaves surface realization outside the evaluated component. Reference models use different prediction units and conditioning, while earlier unrestricted-output results use separate configurations. Pretrained linguistic resources and the corpus index supplement the trainable models. Generalization to specialized document collections, downstream tasks, and foundation-model training remains to be established.

\section*{Ethical Considerations}

Corpus-derived associations can reproduce biases in the text and parser. Inspectable adjacency helps audit stored relationships but does not make neural predictions faithful explanations or establish suitability for high-stakes decisions. In private document collections, rare lexical types and relations may reveal sensitive information; the index requires appropriate access controls and data governance. Untrusted corpus updates may introduce misleading relationships. Privacy protection and poisoning resistance are not evaluated. Data use and redistribution must respect applicable corpus and software licenses.

\bibliography{depmem_refs}
\appendix

\section{Hyperparameters and Environment}
\label{app:hyper}

\begin{table*}[h]
\centering
\small
\begin{tabular}{lcc}
\toprule
\textbf{Hyperparameter} & \textbf{PTB} & \textbf{WT2} \\
\midrule
Train masks / sentence & $\le$1000 & $\le$1000 \\
Eval masks / sentence & 1 & 1 \\
Batch size (train / eval) & 1024 / 64 & 1024 / 64 \\
GCN hidden size / layers & 512 / 4 & 512 / 4 \\
Classifier sizes & 512/1024/1024 & same \\
Dropout & 0.1 & 0.1 \\
Optimizer / learning rate & Adam / $10^{-3}$ & same \\
Weight decay & $8\times10^{-5}$ & $8\times10^{-5}$ \\
LR schedule & Plateau & Plateau \\
Epochs & 100 & 100 \\
$\alpha$ (contrastive) / $\gamma$ (filter) / structural loss weight & 1.2 / 0.4 / 0 & same \\
Adaptive softmax cutoffs & none & 15k/25k \\
Seconds per epoch (one GPU) & 187.6$\pm$1.0 & 380.7$\pm$1.9 \\
\bottomrule
\end{tabular}
\caption{Training and decoding hyperparameters.}
\label{tab:hyper}
\end{table*}

The reported environment is Python 3.10, PyTorch 2.1, PyTorch Geometric 2.7, and spaCy 3.8.11 on a machine with $2\times$ Intel Xeon Gold 6326 CPUs (64 logical cores), $8\times$ NVIDIA L40S (46\,GB) GPUs, NVIDIA driver 550, and CUDA 12.4. Timing figures refer to one GPU. Primary seeds are 42, 43, and 44.

\section{Component Comparisons}
\label{app:ablation}

\begin{table}[t]
\centering
\footnotesize
\setlength{\tabcolsep}{3pt}
\begin{tabular}{lccc}
\toprule
\textbf{Setting (PTB, covered)} & \textbf{PPPL} & \textbf{Top-1} & \textbf{Top-5} \\
\midrule
Full DepMem-MLM & 8.00 & 46.6 & 61.5 \\
\ \ $-$ contrastive term $\mathcal{L}_{\mathrm{SEM}}$ & 8.03 & 46.1 & 60.9 \\
Alternative output configuration & 59.43 & 27.1 & 46.6 \\
\bottomrule
\end{tabular}
\caption{PTB component and configuration comparisons (seed 42). The alternative output row is a configuration-level comparison, not an isolated adaptive-softmax ablation.}
\label{tab:ablation}
\end{table}

The full configuration improves PPPL from 8.03 to 8.00, top-1 from 46.1 to 46.6, and top-5 from 60.9 to 61.5 relative to removing the contrastive term (Table~\ref{tab:ablation}). These seed-42 results describe the training-term comparison; the inference-time semantic filter is a separate decoding option. The alternative output configuration reports PPPL 59.43, top-1 27.1, and top-5 46.6. The table identifies this as a configuration comparison, since the primary PTB setup uses no adaptive cutoffs.

\section{Interpreting the Evaluation}
\label{app:reporting}

Sampled reconstruction PPPL, exhaustive candidate-size statistics, and candidate-conditioned control scores refer to distinct evaluation passes. The first uses the full-vocabulary probability of one target per eligible sentence. The second enumerates candidate sets and counts empty sets as zero. The third depends on the support of its candidate graph and is interpreted only within the separate control configuration. These populations and normalization choices must remain distinct.

Trainable parameter totals describe the neural predictors. The pretrained parser, lexical space $\mathbf Z$, and corpus index are reported as additional linguistic resources. Reference architectures use their respective target vocabularies and masking schemes, as specified in the main results section.

Graph-construction word counts (Table~\ref{tab:depmemstats}) and conventional sequence-benchmark token counts (\S\ref{sec:exp}) summarize their respective representations and are reported separately. Table~\ref{tab:depmemstats} preserves the reported construction summaries; its edge counts are not used as a count of distinct labeled tuples or to derive a compression ratio.

\paragraph{External-resource specification.}
The pretrained lexical space $\mathbf Z$ supplements the parser, corpus index, and trainable predictor. Its source model, training corpus, dimensionality, and update policy are not documented in the retained experiment description. The auxiliary-term comparison isolates the loss term rather than removal of all pretrained resources. Accordingly, parameter counts characterize predictor size, not the complete cost or data requirements of the linguistic-resource pipeline.

\section{Surface Realization Boundary}
\label{app:surface}

Surface realization would complement lemma--POS reconstruction with contextual morphological features and irregular-form handling. This extension is not evaluated end-to-end here. If $f(l,t,a)=w$ maps lemma $l$, POS $t$, and morphological features $a$ to surface word $w$, the extended distribution would be
\begin{equation}
p(w\mid c)=\sum_{(l,t,a):f(l,t,a)=w}p(l,t\mid c)\,p(a\mid l,t,c).
\end{equation}
\section{AI Assistance Disclosure}
AI assistants supported coding, literature search and verification, claim review, and manuscript revision. The authors are responsible for the final claims and sources.

\end{document}